\documentclass[11pt,a4paper]{article}

\usepackage[T1]{fontenc}
\usepackage[a4paper,margin=2.5cm]{geometry}
\usepackage{amsmath,amssymb}
\usepackage{newtxtext,newtxmath}
\usepackage{graphicx}
\usepackage{xcolor}
\usepackage{array}
\usepackage{booktabs}
\newcolumntype{L}[1]{>{\raggedright\arraybackslash}p{#1}}
\usepackage{microtype}
\usepackage{tikz}
\usetikzlibrary{arrows.meta, positioning, backgrounds, fit, calc}
\usepackage{pgfplots}
\pgfplotsset{compat=1.18}
\usepackage[
  colorlinks=true,
  linkcolor=blue!50!black,
  citecolor=blue!50!black,
  urlcolor=blue!50!black,
  pdftitle={Semantically aligned fault diagnosis from PFMEA to sensor observations},
  pdfauthor={Lukas Bahr, Jakob Wagner, R\"udiger Daub}
]{hyperref}
\usepackage[capitalise]{cleveref}

\newcommand{\doublequotes}[1]{``#1''}

\newtheorem{assumption}{Assumption}
\crefname{assumption}{Assumption}{Assumptions}

\makeatletter
\renewcommand\paragraph{\@startsection{paragraph}{4}{\z@}%
  {1.5ex \@plus 0.3ex \@minus 0.1ex}%
  {-1em}%
  {\normalfont\normalsize\itshape}}
\makeatother

\title{Semantically aligned fault diagnosis from PFMEA to sensor observations%
  \thanks{Preprint of a paper accepted at the 20th CIRP Conference on Intelligent Computation in Manufacturing Engineering, to appear in Procedia CIRP. The published version may differ from this preprint. This manuscript is made available under the CC BY-NC-ND 4.0 license.}}

\author{%
  Lukas Bahr\textsuperscript{a,b,*} \qquad Jakob Wagner\textsuperscript{b,c} \qquad R\"udiger Daub\textsuperscript{d,e}\\[1.2ex]
  {\footnotesize\itshape \textsuperscript{a}TUM School of Engineering and Design, Technical University of Munich, Germany}\\
  {\footnotesize\itshape \textsuperscript{b}Digitization Department for Production, BMW Group, Germany}\\
  {\footnotesize\itshape \textsuperscript{c}Cognitive Systems Group, University of Bamberg, Germany}\\
  {\footnotesize\itshape \textsuperscript{d}Institute for Machine Tools and Industrial Management (iwb), Technical University of Munich, Germany}\\
  {\footnotesize\itshape \textsuperscript{e}Fraunhofer Institute for Casting Composite and Processing Technology (IGCV), Fraunhofer-Gesellschaft, Germany}\\[1.2ex]
  {\small * Corresponding author. E-mail: lukas.bahr@tum.de; ORCID: \href{https://orcid.org/0009-0009-5391-0685}{0009-0009-5391-0685}}%
}
\date{}

\begin{document}
\setcounter{footnote}{1}
\maketitle

\begin{abstract}
Process failure mode and effects analysis (PFMEA) is a central quality management artifact in manufacturing, yet its failure descriptions are typically decoupled from sensor observations.
We address this gap by proposing SAFD, a semantically aligned fault-diagnosis method that maps PFMEA failure records to sensor data clusters using a large language model-based agent.
SAFD has four steps: (1) hypothesis generation from PFMEA, (2) feature extraction, (3) unsupervised clustering, and (4) hypothesis-cluster matching.
The resulting alignment yields three diagnostic states: matched, ghost, and silent.
We validate SAFD on a public bearing-fault benchmark and a live industrial laser-welding process.
\end{abstract}


\bigskip

\section{Introduction}
\label{sec:introduction}

In this paper, we propose a semantically aligned fault diagnosis (SAFD) method that maps process failure mode and effects analysis (PFMEA) results to sensor observations.
SAFD maps failure records from PFMEA to failure clusters derived from sensor observations in manufacturing.
PFMEA is a structured risk analysis tool used to identify failure modes, causes, and effects, and to subsequently implement preventive measures~\cite{automotivequalityandprocessimprovementcommitteePotentialFailureMode2021}.
However, PFMEAs are typically static failure representations in natural language, decoupled from process observations~\cite{younusAIOntologyBasedEnhancements2025}.
We refer to this as the semantic alignment gap.

To semantically align PFMEA with failures, one must consider the underlying physical process conditions, which are often latent and therefore only partially observable.
For instance, a degradation of a laser welding nozzle alters the beam focus and therefore the weld quality.
Yet no sensor directly measures nozzle condition, so it is a latent variable inferred from indirect signals, such as reflected laser light.
The identification of failures purely from sensor observations usually involves clustering and manual labeling by domain experts~\cite{golyadkinSensorSCANSelfsupervisedLearning2023}.
However, as data distributions shift and latent process conditions change, failure modes emerge or evolve.
This requires continuous reevaluation of failure clusters.
This is a challenging task, particularly in large manufacturing systems, where the volume of data makes manual labeling expensive.

By leveraging a large language model (LLM)-based agent, SAFD bridges the semantic alignment gap between the failure mode and sensor observations.
Our approach builds upon the set-theoretic failure mode and effects analysis (FMEA) definitions introduced by~\cite{bahrKnowledgeGraphEnhanced2025} and models the manufacturing process following the input-output formulation of statistical quality control~\cite{montgomeryIntroductionStatisticalQuality2009}.
This paper makes three core contributions: (i) a tuple-based definition of the manufacturing process and the PFMEA to establish the necessary conditions for observability and physical grounding, (ii) a four-phase methodology for mapping failure modes to sensor observations, and (iii) an agent implementation, following~\cite{bahrAligningQualityManagement2026}, that automates the alignment.
We validate SAFD on a public bearing-fault benchmark and a live industrial laser-welding process.

The paper is organized as follows.
In Sec.~\ref{sec:background}, we review PFMEA, data-driven fault diagnosis, and AI agents in manufacturing.
In Sec.~\ref{sec:methodology}, we formalize the manufacturing process and PFMEA as tuples and subsequently present the SAFD methodology.
The case studies along discussion are reported in Sec.~\ref{sec:case_study}, and Sec.~\ref{sec:conclusion} concludes the paper.

\section{Background}
\label{sec:background}

\subsection{Process failure mode and effects analysis}
\label{subsec:fmea}
FMEA is an inductive qualitative method used to identify potential failure modes, analyse cause–and–effect relationships, evaluate severity, occurrence, and detectability, and prioritise risks to mitigate failures in products and processes~\cite{automotivequalityandprocessimprovementcommitteePotentialFailureMode2021, isoISO13053220112011}. 
Specifically, PFMEA focuses on identifying and mitigating risks in operational processes, whereas design FMEA targets improving products.
We focus on PFMEA in this paper.

PFMEA presents some limitations in practice.
As noted in~\cite{bahrKnowledgeGraphEnhanced2025}, dealing with FMEAs presents three challenges: (i) the difficulty of identifying error patterns in FMEA documents associated with complex products and manufacturing systems, and (ii) the presence of opaque FMEA documents that lack completeness and integrity due to static and tabular documents.
Another factor is the lack of analytical guidance in FMEA, as traditional FMEA practices are descriptive and rely on expert assessments rather than data-driven analysis~\cite{yazdiNavigatingPowerArtificial2024}.

For instance, a weak weld seam (\textit{failure mode}) may lead to reduced product lifetime (\textit{failure effect}), for which expert assessment might hypothesize \textit{failure causes} such as machine vibrations or insufficient laser power.
Yet, PFMEA provides no analytical guidance for validating those hypotheses, whereas sensor observations may provide empirical evidence of the actual failure cause. 

\subsection{Data-driven fault diagnosis}
\label{subsec:data_drive_fault}
Fault diagnosis aims to describe deviations from healthy operating states that lead to process or product failures.
Detecting process failures typically involves clustering and classification methods, which can be unsupervised, semi-supervised, or supervised~\cite{bahrAligningQualityManagement2026}. 
Unsupervised clustering groups unlabeled sensor observations into discrete clusters via distance metrics, density kernels, or embeddings, whereas semi-supervised variants incorporate prior information to guide labeling~\cite{leiNewClusteringAlgorithmbased2008, leiIntelligentFaultDiagnosis2016, kongSemiSupervisedIncrementalModeling2020}.

Recent publications shift the focus from mere detection to semantically aligned fault diagnosis, bridging the gap between fault descriptions and sensor observations~\cite{liFederatedZeroShotIndustrial2023, yaoDeepSemanticCanonical2025}. 
For instance, to handle rare or unseen faults, the authors in~\cite{liFederatedZeroShotIndustrial2023} propose building a semantic knowledge base that enables complementing sensor observations with fault descriptions.
In~\cite{yaoDeepSemanticCanonical2025}, the authors use a deep semantic canonical correlation embedding model to encode fault data and semantic descriptions.
However, these approaches construct ad hoc latent spaces tailored to specific fault taxonomies, leaving them decoupled from standardized quality management artifacts, such as PFMEA, that AI agents can help to bridge.

\subsection{AI agents in manufacturing}
\label{subsec:agents}
An AI agent is a computational entity that possesses a (i) decision-making policy, (ii) interacts with an environment or other agents through a perception-action loop, and (iii) autonomously orchestrates data, tools, or actions~\cite{russellArtificialIntelligenceModern2022}. 
AI agents can be broadly categorized into decision-making entities and knowledge-reasoning integrators~\cite{bahrAligningQualityManagement2026}. 
Decision-making agents execute tasks such as automating predictive maintenance workflows or invoking statistical routines~\cite{chenSequentialMultiobjectiveMultiagent2025, yaoDeepSemanticCanonical2025}. 
Knowledge-reasoning agents act as cognitive integrators using semantics.
By coupling LLMs with structured knowledge via RAG, agents can ground their reasoning in domain artifacts such as FMEA~\cite{bahrKnowledgeGraphEnhanced2025}.

In this regard, LLM-based agents are well-suited for PFMEA-grounded fault diagnosis.
Interpreting natural-language failure records, formulating testable hypotheses, and matching hypotheses with data-driven clusters requires the combined use of semantic and quantitative reasoning capabilities that are not provided by conventional analysis pipelines~\cite{bahrAligningQualityManagement2026}.
To the authors' knowledge, no existing work joins unsupervised clustering with PFMEA knowledge grounding and LLM-based semantic matching in a single methodology, which we address with SAFD.

\section{Methodology}
\label{sec:methodology}

Consider a manufacturing process $P$ modeled by the tuple
\begin{equation}
P = \langle q, g, X, L, Z, \mathbf{Y} \rangle,
\label{eq:process_tuple}
\end{equation}
where $X$ denotes controllable process input parameters, $L$ represents latent process conditions (e.g., machine wear, system parameters), and $Z$ corresponds to sensor measurements.
The quality output $\mathbf{Y} \in \mathbb{R}^{d_y}$ is defined as $\mathbf{Y} = q(X, L) + \epsilon_P$, where $q(\cdot)$ is an unknown process function and $\epsilon_P$ denotes process noise~\cite{montgomeryIntroductionStatisticalQuality2009}. 
Sensor observations are measured by $Z = g(X, L) + \epsilon_Z$, where $\epsilon_Z$ is measurement noise.

Following the set-theoretic definition of~\cite{bahrKnowledgeGraphEnhanced2025}, we define the PFMEA as a finite set of discrete failure records $R = \{r_1, r_2, \dots, r_n\}$~\cite{automotivequalityandprocessimprovementcommitteePotentialFailureMode2021}.
Each record $r_i \in R$ represents a single row in the PFMEA and is defined by the tuple
\begin{equation}
r_i = \langle K_i, F_i, E_i, S_i, C_i, P_i, O_i, \Delta_i, D_i, \mathrm{AP}_i \rangle.
\label{eq:fmea_tuple}
\end{equation}
Here, the failure mode $F_i$ occurs at process step $K_i$ and results in failure effect $E_i$ (rated by severity $S_i$).
$F_i$ arises from a set of failure causes $C_i$, mitigated by prevention controls $P_i$ (rated by occurrence $O_i$) and detection controls $\Delta_i$ (rated by detectability $D_i$).
The action priority $\mathrm{AP}_i$ aggregates the overall risk of $F_i$ from $S_i$, $O_i$, and $D_i$ per~\cite{automotivequalityandprocessimprovementcommitteePotentialFailureMode2021}.

\subsection{Semantically aligned fault diagnosis}

\tikzset{
  box/.style={
    rectangle, draw=black, fill=gray!12,
    text width=2.4cm, align=center,
    font=\small, inner sep=4pt, minimum height=0.85cm
  },
  statebox/.style={
    rectangle, draw=#1!60!black, fill=#1!25,
    text width=2.0cm, align=center,
    font=\small, inner sep=4pt, minimum height=0.85cm
  },
  arr/.style={-{Stealth[length=5pt]}, thick},
  arrd/.style={arr, dashed, gray}
}
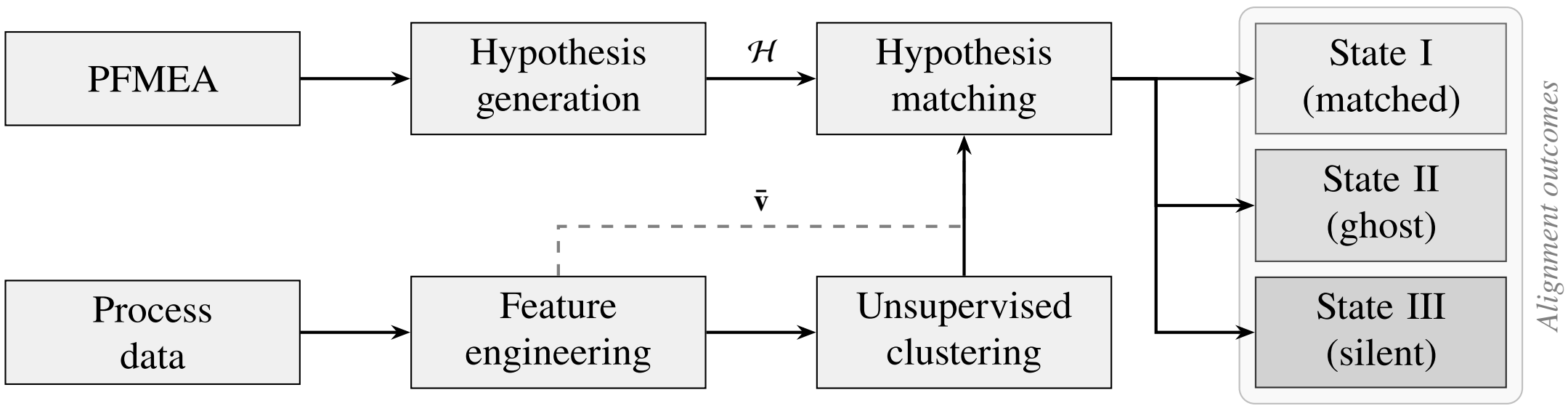
\begin{figure}[t] 
\centering
\begin{tikzpicture}[node distance=0.9cm and 1.0cm]
\node[box] (fmea)  {PFMEA};
\node[box, right=of fmea]  (hyp)   {Hypothesis\\generation};
\node[box, right=of hyp]   (match) {Hypothesis\\matching};
\node[box, below=1.4cm of fmea]  (data) {Process\\data};
\node[box, right=of data]        (feat) {Feature\\engineering};
\node[box, right=of feat]        (clus) {Unsupervised\\clustering};
\node[statebox=gray!60!white,         right=1.3cm of match]                 (sI)  {State I \\ (matched)};
\node[statebox=gray!60!black,            right=1.3cm of clus, yshift=0cm] (sIII) {State III \\ (silent)};
\node[statebox=gray!100!white] at ($(sI)!0.5!(sIII)$)                 (sII)  {State II\\ (ghost)};
\draw[arrd] (feat.north) -- ++(0,0.45) -| (match.south)
  node[near start, above, font=\scriptsize, color=black] {$\mathbf{\bar{v}}$};
\draw[arr] (fmea) -- (hyp);
\draw[arr] (hyp)  -- (match)
    node[midway, above, font=\scriptsize, color=black] {$\mathcal{H}$};
\draw[arr] (data) -- (feat);
\draw[arr] (feat) -- (clus);
\draw[arr] (clus.north) -- (match.south);
\draw[arr] (match.east) -- ++(0.4,0) |- (sI.west);
\draw[arr] (match.east) -- ++(0.4,0) |- (sII.west);
\draw[arr] (match.east) -- ++(0.4,0) |- (sIII.west);
\begin{scope}[on background layer]
  \node[rectangle, rounded corners=4pt, draw=gray!50, fill=gray!5,
        inner sep=4pt, fit=(sI)(sII)(sIII)] (outcomebox) {};
\end{scope}
\node[font=\scriptsize\itshape, text=gray, rotate=90, anchor=center]
  at ([xshift=7pt]outcomebox.east) {Alignment outcomes};
\end{tikzpicture}
  \caption{Four-step SAFD methodology mapping PFMEA to sensor observations: (1) hypothesis generation from failure records, (2) feature extraction, (3) unsupervised clustering, and (4) cluster-to-hypothesis matching with alignment outcomes.}
    \label{fig:methodology}
\end{figure}

The core challenge in fault diagnosis lies in connecting semantic information from PFMEA records $R$ and the physical process $P$.
Although the PFMEA provides a structured risk assessment, its failure descriptions are not explicitly mapped to the sensor data.
Our objective is to bridge this gap by inducing a mapping
\begin{equation}
\Psi: Z \rightarrow F \cup \{f_\emptyset, \perp\}
\label{eq:observation_mapping}
\end{equation}
of a discrete failure modes $F$ directly from the observable sensor space $Z$, where $f_\emptyset$ denotes healthy operation space, and $\perp$ denotes an unknown operation space.

In practice, $\Psi$ is realized by the proxy $\hat{\Psi}$, which approximates the mapping through two intermediate steps
\begin{equation}
    Z \xrightarrow{\text{cluster}} \mathcal{K}_Z \xrightarrow{\hat{\Psi}} \mathcal{H} \cup \{f_\emptyset, \perp\},
\end{equation}
where $\mathcal{K}_Z$ denotes the set of clusters identified from $Z$, and $\mathcal{H}$ the set of hypotheses derived from $F$.

\begin{assumption}[Sensor distinguishability]
    \label{ass:distinguishability}
    For any two distinct conditions $F_i \neq F_j$ in $F \cup \{f_\emptyset, \perp\}$, the induced sensor distributions $g(X, L_i) + \epsilon_Z$ and $g(X, L_j) + \epsilon_Z$ are statistically distinguishable under any fixed operating conditions $X$.
\end{assumption}

\begin{assumption}[PFMEA physical grounding]
    \label{ass:grounding}
    Every failure mode $F_i \in F$ corresponds to a physically realizable region $L_i \subset \mathbb{R}^{d_l}$, with $L_i \cap L_j = \emptyset$ for $i \neq j$.
\end{assumption}

We propose a semantically aligned fault diagnosis (SAFD) method for PFMEA to achieve \cref{eq:observation_mapping}.
SAFD consists of four steps: (1) hypothesis generation from PFMEA, (2) feature computation from sensor measurements, (3) unsupervised clustering from features, and (4) matching of hypotheses and clusters. 
\cref{fig:methodology} illustrates the approach.

\paragraph{(1) Hypothesis generation from PFMEA.}
Given the PFMEA set of records $R$, we translate each failure row $r_i$ into one or multiple testable hypotheses.
Where $C_i = \{c_{i,1}, \dots, c_{i,|C_i|}\}$ contains disjoint failure causes, such as \doublequotes{insufficient laser power} and \doublequotes{beam misalignment}, we decompose each cause $c_{i,j}$ into a separate hypothesis.
This yields $\mathcal{H}_i = \{h_{i,1}, \dots, h_{i,|C_i|}\}$ where $\mathcal{H} = \bigcup_i \mathcal{H}_i$. 
Each hypothesis is a tuple $h_{i,j} = \langle \mathcal{D}_{i,j}, \sigma_{i,j} \rangle$ where $\mathcal{D}_{i,j}$ is the set of diagnostic features required to detect $c_{i,j}$, and $\sigma_{i,j}$ is a quantified description of the expected sensor signature (e.g., kurtosis $\in [6, 10]$).

\paragraph{(2) Feature computation.}
From each sensor channel $z_k \in Z$ we extract a feature vector $\boldsymbol{\phi}_k \in \mathbb{R}^{m_k}$comprising time-domain, frequency-domain, and envelope statistics.
The hypothesis set $\mathcal{H}$ is additionally inspected for required diagnostic features $\mathcal{D}_{i,j}$ absent from the predefined set, which are computed and appended to $\boldsymbol{\phi}_k$.
The per-channel vectors are then concatenated into a single feature vector $\boldsymbol{\phi} = [\boldsymbol{\phi}_1, \dots, \boldsymbol{\phi}_K] \in \mathbb{R}^m$, where $m = \sum_k m_k$.
This yields in the feature matrix $\mathrm{V} \in \mathbb{R}^{n \times m}$, where $n$ denotes the number of observations.
We additionally compute a healthy baseline centroid $\boldsymbol{\mu}_\emptyset \in \mathbb{R}^m$ from nominal observations, which is used in Step~4 to ground hypothesis matching.
  
\paragraph{(3) Unsupervised clustering.}
We apply $k$-means clustering to the standardized feature matrix $\tilde{\mathrm{V}}$ across a range of candidate cluster counts $k$.
Under Asm.~\ref{ass:distinguishability} and~\ref{ass:grounding}, distinct failure modes induce approximately separable regions in feature space.
For each candidate $k$, we compute the silhouette score $s(k)$ and assess the regularity of cluster sizes.
The optimal partition $k^*$ is selected by jointly maximizing $s(k)$ while rejecting partitions that introduce near-singleton clusters.
This gives us a set of discrete clusters $\mathcal{K}_Z = \{\kappa_1, \kappa_2, \dots, \kappa_{k^*}\}$, where the centroid of each cluster $\kappa_l$ is denoted $\bar{\mathbf{v}}_l \in \mathbb{R}^m$.

\paragraph{(4) Matching of hypotheses and clusters.}
Given $\mathcal{K}_Z$ along centroids $\bar{\mathbf{v}}$, baseline centroid $\boldsymbol{\mu}_\emptyset$, and hypothesis set $\mathcal{H}$, we seek an assignment $\hat{\Psi}: \mathcal{K}_Z \rightarrow \mathcal{H} \cup \{f_\emptyset, \perp\}$ to realize~\cref{eq:observation_mapping}.
Each cluster $\kappa_l$ is assigned to the hypothesis $h_{i,j}$ whose expected signature $\sigma_{i,j}$ is satisfied by the centroid $\bar{\mathbf{v}}$.
If no hypothesis is satisfied, $\kappa_l$ is assigned to $\perp$.
The output is a structured set of assignments recording each cluster, its matched hypothesis, and the supporting reasoning.

Subsequently, we can partition the assignments into three states.
States~I and~II partition $\mathcal{K}_Z$ by whether a match is accepted.
State~III is defined over $\mathcal{H}$ and captures hypotheses with no empirical support in $\mathcal{K}_Z$:
\begin{itemize}
    \item \textit{State~I (matched):} 
    $\mathcal{K}^\mathrm{I} = \{\kappa_l \mid \hat{\Psi}(\kappa_l) \in \mathcal{H}\}$.
    A domain expert validates the cluster-to-failure-mode link and activates prevention 
    controls $P_i$.
    \item \textit{State~II (ghost):} 
    $\mathcal{K}^\mathrm{II} = \{\kappa_l \mid \hat{\Psi}(\kappa_l) = \perp\}$.
    A diagnostician investigates the unmatched cluster and, if physically justified, extends 
    the PFMEA with a newly identified failure mode $F_\mathrm{new}$.
    \item \textit{State~III (silent):} 
    $\mathcal{H}^\mathrm{III} = \mathcal{H} \setminus \mathrm{ran}(\hat{\Psi})$, where $\mathrm{ran}(\hat{\Psi})$ 
    denotes the set of hypotheses assigned to at least one cluster.
    An expert uses documented observability gaps to propose targeted sensor upgrades.
    State~III is defined over $\mathcal{H}$, not $\mathcal{K}_Z$, 
    reflecting that silent failures leave no identified cluster.
\end{itemize}

\subsection{Agent operationalization}
To operationalize SAFD, we implement an AI agent $\mathcal{A} = \langle \mathcal{M}_\text{LLM}, \mathcal{T} \rangle$ following~\cite{bahrAligningQualityManagement2026}, where $\mathcal{M}_\text{LLM}$ is an LLM and $\mathcal{T}$ is a set of computational tools.
The semantic steps, hypothesis generation (Step~1) and cluster-to-hypothesis matching (Step~4), are executed by $\mathcal{M}_\text{LLM}$, which reads the PFMEA records $R$ to produce $\mathcal{H}$ with signatures $\sigma_{i,j}$ and diagnostic features $\mathcal{D}_{i,j}$.
In Step~4, $\mathcal{M}_\text{LLM}$ realizes $\hat{\Psi}$ by comparing each cluster centroid $\bar{\mathbf{v}}_l$ against the expected signatures $\sigma_{i,j}$ in $\mathcal{H}$.
The computational steps are delegated to dedicated tools.
$t_\text{feat} \in \mathcal{T}$ computes the feature matrix $\mathrm{V}$, appending any additional features $\mathcal{D}_{i,j}$ identified by $\mathcal{M}_\text{LLM}$.
$t_\text{cluster} \in \mathcal{T}$ evaluates candidate cluster counts and returns silhouette scores $s(k)$, from which $\mathcal{M}_\text{LLM}$ selects $k^*$ and obtains centroids $\bar{\mathbf{v}}_l$.
A domain expert validates the output at each step.

\section{Case study}
\label{sec:case_study}

\subsection{Case study I: Bearing fault diagnosis}

\label{subsec:case_study_bearing}
\begin{table}[t]
\centering
\caption{Overview of PFMEA failure modes along key discriminating hypothesis features.}
\label{tab:hypotheses}
\small
\setlength{\tabcolsep}{4pt}
\begin{tabular}{L{0.07\textwidth}L{0.24\textwidth}L{0.11\textwidth}L{0.48\textwidth}}
\toprule
ID & Failure mode & Hypothesis & Key discriminating features \\
\midrule
$f_0$ & Outer ring single-point damage &
$h_0$ &
High \texttt{envelope\_bpfo\_score}; kurtosis~$>5$; low shaft modulation \\
$f_1$ & Inner ring single-point damage &
$h_1$ &
High \texttt{envelope\_bpfi\_score}; elevated \texttt{shaft\_harmonic\_score}; \newline BPFI sidebands at $f_{\text{BPFI}} \pm f_r$ \\
$f_2$ & Repetitive outer ring fatigue &
$h_2$ &
Elevation for \texttt{envelope\_bpfo\_score} and \texttt{shaft\_harmonic\_score}; \newline kurtosis reduced \\
$f_3$ & Inner ring single fatigue &
$h_3$ &
Kurtosis collapse~$<3$; spectral entropy elevated; \newline harmonic scores near noise floor \\
$f_4$ & Rolling element subsurface \newline fatigue crack &
$h_4$ &
Light elevation at \texttt{envelope\_bsf\_score}; kurtosis, RMS, and \texttt{shaft\_harmonic\_score} close to healthy baseline \\
\bottomrule
\end{tabular}
\end{table}

The first case study evaluates SAFD on the Paderborn University bearing dataset, a publicly available benchmark collected from a drive-test rig for ball bearings of type~6203~\cite{lessmeierConditionMonitoringBearing2016}.%
\footnote{Paderborn bearing dataset available at \url{https://mb.uni-paderborn.de/kat/forschung/bearing-datacenter/data-sets-and-download}.}
The dataset provides synchronous measurements for artificial and real bearing damages.
The dataset contains sensor measurements $Z$ of motor phase currents and vibration signals, sampled synchronously at $f_s = 64\,\text{kHz}$, across four operating conditions of the controlled parameters for 4\,s.
Each bearing damage is described by damage type, location, extent level, and occurrence method, serving as the basis for constructing the PFMEA.

\paragraph{Dataset composition.}
We use six bearing conditions, each with $n=20$ samples, for the operation condition (\doublequotes{N15\_M07\_F10}).
The bearing codes for the case study are: \textit{K001}, healthy baseline; \textit{KA01}, artificial single-point outer ring damage; \textit{KI01}, artificial single-point inner ring damage; \textit{KA16}, real single-point outer ring damage; \textit{KI16}, real single-point inner ring damage; \textit{KB24}, real distributed outer and inner ring damage.

\paragraph{Hypotheses generation from PFMEA.}
A PFMEA is constructed for four ($f_0-f_3$) of the five damage-bearing conditions present 
in the dataset.
From each failure record, the agent derives a hypothesis specifying the discriminating features required for detection (cf.\ Tab.~\ref{tab:hypotheses}).
We use the vibration signal as the diagnostic measurement.
For fault frequencies specific to the bearing geometry, the agent requests six custom features absent from the predefined feature set, such as \texttt{envelope\_bpfo\_score}.
The combined outer-and inner-ring damage condition (KB24) is excluded from the PFMEA to simulate a ghost failure mode.
A silent failure mode ($f_4$) is simulated by incorporating a rolling-element fatigue crack as an additional PFMEA record.

An exemplary record $r_i$ for outer ring single-point damage $f_0$ reads:
$K_i$~=~bearing operation in electromechanical drive system;
$F_i$~=~single-point spall on outer ring raceway;
$E_i$~=~periodic vibration impulse at ball pass frequency outer race (BPFO) and harmonics;
$C_i$~=~localized surface fatigue at a fixed point on the stationary outer ring;
$P_i$~=~envelope analysis at BPFO harmonics with kurtosis monitoring;
$\Delta_i$~=~envelope peaks at BPFO, kurtosis ${>}5$, absence of shaft modulation at $f_r$.

\paragraph{Feature computation and unsupervised clustering.}
The agent computes $m = 25$ features, yielding $\mathrm{V} \in \mathbb{R}^{100 \times 25}$ with 19 canonical time- and frequency-domain statistics plus six custom bearing-specific features drawn from $\mathcal{D}_{i,j}$.
The healthy baseline $\boldsymbol{\mu}_\emptyset \in \mathbb{R}^{25}$ is computed from the 20 nominal observations, which are excluded from $\mathrm{V}$ and serve as a reference baseline for ratio computation.
Notably, healthy kurtosis (${\approx}10.7$) is already elevated relative to the Gaussian baseline of 3.0.
$k$-means clustering is applied to the standardized feature matrix $\tilde{\mathrm{V}}$, resulting in a silhouette score $s = 0.741$ for $k^* = 5$.

\paragraph{Hypothesis cluster matching.}
The five cluster centroids $\bar{\mathbf{v}}_l$, together with the standardized feature matrix $\tilde{\mathrm{V}}$, the healthy baseline $\boldsymbol{\mu}_\emptyset$, and the hypothesis set $\mathcal{H}$, are presented to the agent.
The agent reasons empirically from the full feature matrix, combining statistical comparison with domain knowledge from the PFMEA cause-and-effect descriptions.

\paragraph{Results.}
\begin{table}[t]
\centering
\caption{Selected cluster features along hypothesis assignments.
All values are cluster means.
Ratios ($\times$) are relative to the healthy baseline, $\mu_\emptyset$.
Root-mean-square (RMS) captures the total signal energy.
BPFO and BPFI scores are envelope-spectrum power fractions at the respective harmonic series.
The shaft score is the corresponding fraction at shaft-rate harmonics.}
\label{tab:assignments}
\small
\setlength{\tabcolsep}{3pt}
\begin{tabular}{L{0.07\textwidth}L{0.08\textwidth}L{0.09\textwidth}L{0.11\textwidth}L{0.11\textwidth}L{0.11\textwidth}L{0.21\textwidth}L{0.11\textwidth}}
\toprule
Cluster & RMS & Kurtosis & BPFO & BPFI & Shaft & Assignment & Ground truth \\
 & $(\times \mu_\emptyset)$ & (abs.) & \texttt{score} ($\times$) & \texttt{score} ($\times$) & \texttt{score} ($\times$) & & \\
\midrule
C4 & $1.00\times$ & 10.7  & $1\times$    & $1\times$   & $1\times$    & Healthy & K001 \\
C2 & $1.34\times$ & 11.69 & $138\times$  & $0.1\times$ & $5.9\times$  & Matched, $h_0$ (outer single)  & KA01 \\
C0 & $1.66\times$ & 14.33 & $3\times$    & $12\times$  & $8.4\times$  & Matched, $h_1$ (inner single)  & KI01 \\
C1 & $1.49\times$ & 3.01  & $66\times$   & $0.2\times$ & $3.2\times$  & Matched, $h_2$ (outer distributed) & KA16 \\
C5 & $0.97\times$ & 2.08  & $6.4\times$  & $5.2\times$ & $5.9\times$  & Matched, $h_3$ (inner distributed) & KI16 \\
C3 & $2.39\times$ & 5.51  & $3.3\times$  & $6.5\times$ & $18.7\times$ & Ghost & KB24 \\
\bottomrule
\end{tabular}
\end{table}

\begin{figure}[t]
\centering
    \includegraphics[width=0.75\textwidth]{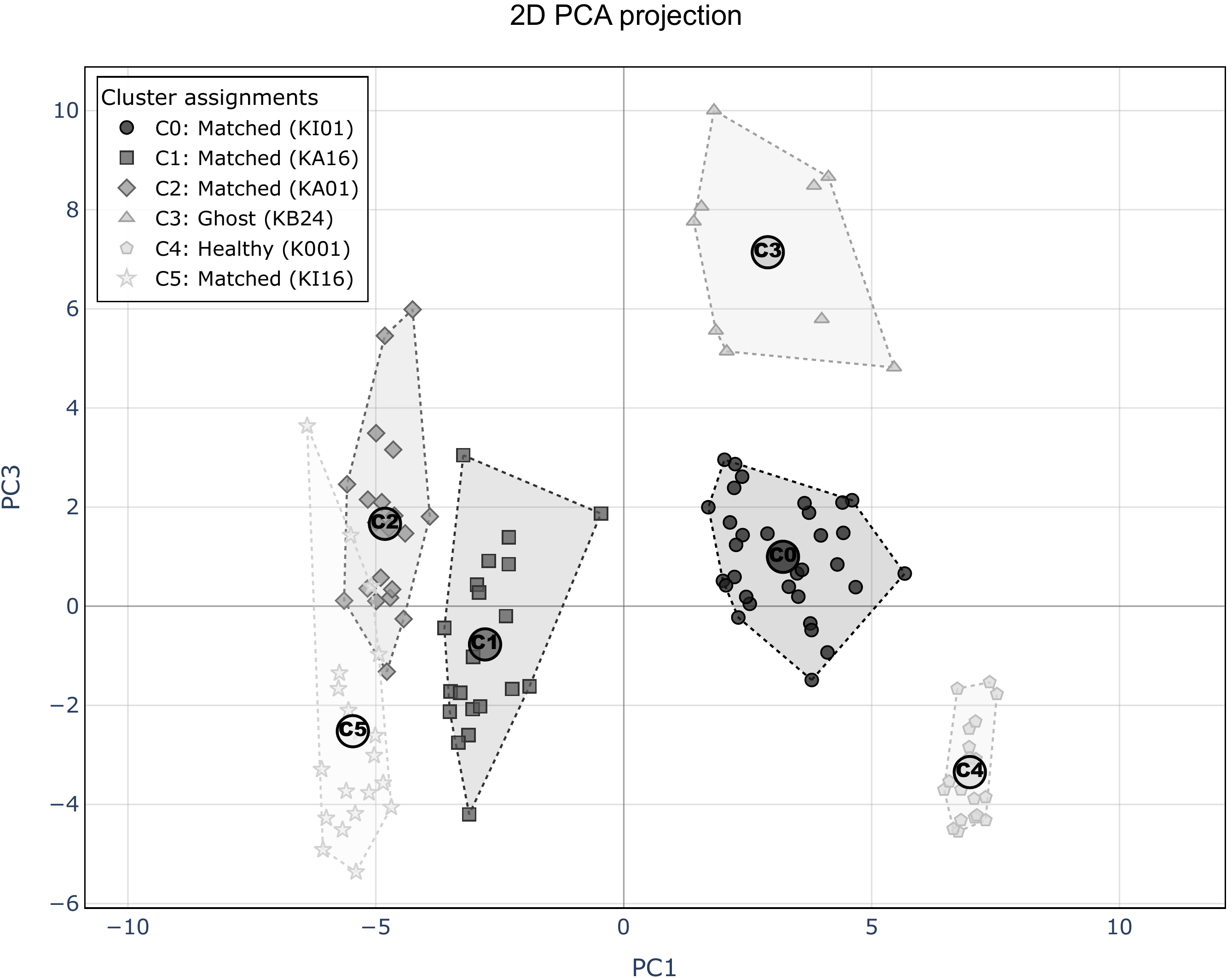}
    \caption[]{Results from unsupervised clustering as 2D PCA projection with SAFD assigned diagnostic states.}
    \label{fig:2D_pca}
\end{figure}

Each assignment is consistent with the PFMEA.
Tab.~\ref{tab:assignments} summarizes the centroid profiles and resulting assignments, and Fig.~\ref{fig:2D_pca} the 2D PCA projection from the unsupervised clustering.
The agent matches (State~I):
(i)~C2~$\to$~$h_0$, dominant BPFO score ($138\times$) with BPFI suppressed below baseline, confirming a stationary outer ring locus;
(ii)~C0~$\to$~$h_1$, the highest kurtosis of all fault clusters combined with the highest 
BPFI score ($12\times$) and the highest BPFI sideband ratio, confirming shaft-rate amplitude 
modulation characteristic of a rotating inner ring defect;
(iii)~C1~$\to$~$h_2$, elevated BPFO ($66\times$) coexisting with near-Gaussian kurtosis, 
signature of distributed outer ring damage;
(iv)~C5~$\to$~$h_3$, kurtosis collapsed below the Gaussian baseline, indicating complete 
loss of impulsiveness from distributed inner raceway damage.

Cluster C3 exhibits elevated BPFO, BPFI, and shaft harmonic scores alongside the highest RMS ($2.39\times$), matching no entry in $\mathcal{H}$.
The agent correctly classifies it as a ghost cluster (State~II) and proposes an extension to the PFMEA to facilitate clear identification.
Hypothesis $h_4$ is correctly identified as a silent failure mode (State~III) matching no cluster.

All five failure clusters achieve purity of $1.0$ against ground-truth labels.
Notably, $h_0$ predicted low shaft modulation for the stationary outer ring defect, whereas the measured shaft harmonic score was $5.9\times$ the healthy baseline.
Despite this, the assignment C2~$\to$~$h_0$ remained unambiguous, as the dominant BPFO score ($138\times$) uniquely satisfied $h_0$.

\subsection{Case study II: Laser welding}
\label{subsec:case_study_laser_welding}

The second case study evaluates SAFD on a laser welding process, validating practical applicability in a real manufacturing process.
Due to confidentiality constraints, we are unable to provide the level of detail described in Sec.~\ref{subsec:case_study_bearing} or publish the dataset.

\paragraph{Dataset composition.}
The diagnostic signals are acquired by a photodiode-based sensor system that captures four channels: thermal radiation, plasma emission, laser energy, and reflected laser light~\cite{you_review_2014}.
The dataset comprises three failure categories and a nominal class, with at least ten time-series samples per failure mode.
In total, the dataset contains 196 failures and 200 nominal measurements.
The PFMEA was created by internal process experts and contains three distinct failure mode families, $f_\alpha$, $f_\beta$, and $f_\gamma$.

\paragraph{SAFD application.}
From the 196 observations across four sensor channels, the agent extracts $m_k = 19$ canonical features per channel, resulting in $\mathrm{V} \in \mathbb{R}^{196 \times 76}$.
No custom features are requested, as the PFMEA hypotheses did not identify diagnostic features beyond the predefined set.
The healthy baseline $\boldsymbol{\mu}_\emptyset \in \mathbb{R}^{76}$ is computed from nominal observations.
$k$-means is applied with $k^* = 4$, selected based on the silhouette score and domain plausibility.
The resulting clusters are subsequently matched to the hypothesis set $\mathcal{H}$.

\paragraph{Results.}
\begin{figure}
    \centering
    \begin{tikzpicture}
\begin{axis}[
  width=7.5cm,
  height=5cm,
  enlargelimits=false,
  xlabel={Predicted cluster},
  ylabel={Ground truth},
  xlabel style={font=\footnotesize},
  ylabel style={font=\footnotesize},
  title style={font=\small\bfseries, yshift=2pt},
  xtick={0,1,2,3},
  ytick={0,1,2},
  xticklabels={$f_\alpha$, $f_\beta$, $f_\gamma$, ghost},
  yticklabels={$f_\gamma$, $f_\beta$, $f_\alpha$},
  xticklabel style={font=\footnotesize, anchor=center, yshift=-6pt},
  yticklabel style={font=\footnotesize},
  tick align=outside,
  xtick pos=bottom,
  ytick pos=left,
  colormap={white}{gray(0cm)=(1); gray(1cm)=(1)},
  point meta min=0,
  point meta max=1,
]
\addplot[
  matrix plot*,
  draw=black,
  point meta=explicit,
  mesh/cols=4,
  nodes near coords,
  nodes near coords style={
    font=\footnotesize\bfseries,
    anchor=center,
    text=black,
    /pgf/number format/fixed,
    /pgf/number format/fixed zerofill,
    /pgf/number format/precision=0,
  },
  every node near coord/.append style={
    text=black,
  },
] table [meta=z, col sep=comma] {
x,y,z
0,0,0
1,0,2
2,0,10
3,0,3
0,1,0
1,1,42
2,1,0
3,1,4
0,2,135
1,2,0
2,2,0
3,2,0
};
\end{axis}
\end{tikzpicture}
    \caption{Confusion matrix of ground-truth failure mode labels versus
    SAFD-predicted cluster labels.}
    \label{fig:cs_2_confusion_matrix}
\end{figure}
Fig.~\ref{fig:cs_2_confusion_matrix} shows the confusion matrix of ground-truth labels versus SAFD-predicted clusters.
$f_\alpha$ is correctly classified in all 135 cases.
$f_\beta$ is largely correctly assigned, with 42 of 46 correct samples; the remaining four are assigned to a ghost state.
$f_\gamma$ is partially resolved, with 10 of 15 samples correctly assigned, three assigned to a ghost state, and two misclassified into the $f_\beta$ cluster.
The overall assignment rate of the failure clusters is $95.41\,\%$.

\subsection{Discussion}
\label{subsec:discussion}

\paragraph{Semantic alignment without labeled data.}
In the bearing case study, SAFD correctly maps all five matched clusters to their ground-truth failure modes and identifies one ghost cluster and one silent failure mode.
The laser-welding study confirms partial transferability to a real industrial setting: $f_\alpha$ and $f_\beta$ are recovered with high accuracy, whereas $f_\gamma$ is only partially resolved.
The results indicate that qualitative PFMEA cause-and-effect descriptions are sufficient to guide feature selection and relative comparison, while quantitative precision in the hypotheses can support a more robust semantic alignment.

\paragraph{Robustness of hypothesis matching.}
The bearing study provides a concrete illustration of matching robustness.
Hypothesis $h_0$ predicts low shaft-rate modulation for the stationary outer ring defect, whereas the measured shaft harmonic score is $5.9\times$ the healthy baseline, reflecting secondary coupling through bearing kinematics and drive-train resonances.
Despite this magnitude error, the assignment $\text{C2} \to h_0$ remains unambiguous.
The dominant BPFO score ($138\times$) and the suppression of BPFI below baseline jointly constitute a discriminating signature that no other hypothesis satisfies.
This suggests that the Phase~4 matching step is robust to semantic uncertainties in individual hypothesis features, given that the PFMEA correctly identifies the discriminating features for each failure mode.

\paragraph{Failure of separability and PFMEA completeness.}
In the laser-welding study, we argue that the partial misclassifications of $f_\gamma$ as $f_\beta$ samples and the appearance of ghost states arise from two causes.
First, the signal observations of $f_\gamma$ and $f_\beta$ partially overlap under the current 19-feature set, violating Asm.~\ref{ass:distinguishability} for this failure pair.
A total of seven samples of $f_\gamma$ and $f_\beta$ lie far from their centroids, leading to misclassifications as an additional cluster and, subsequently, a ghost state.
Second, some hypotheses build upon incorrect process assumptions.
The quality and completeness of the PFMEA, and in particular the accuracy of the failure cause descriptions, paired with agents' process knowledge, constrain the quality of hypotheses and, therefore, the correctness of the matching.
Additional process documentation presented to the agent might mitigate this issue.

\paragraph{Limitations.}
Asm.~\ref{ass:grounding} requires geometrically distinguishable clusters in feature space.
In settings with low silhouette scores or physically similar failure modes, the matching step is ambiguous. 
The bearing PFMEA is furthermore constructed based on a complete failure categorization scheme.
In a fully prospective deployment, PFMEA completeness cannot be assumed.
Finally, the laser-welding results cannot be independently reproduced due to data confidentiality, and ground-truth labels are assigned based on expert judgments.

\section{Conclusion}
\label{sec:conclusion}
In this paper, we propose SAFD, a method that bridges the semantic alignment gap between PFMEA failure records and unlabeled sensor observations.
An LLM agent extracts hypotheses from failure records and matches them to unsupervised clusters, yielding three alignment states: matched, ghost, and silent.
These states enable the activation of prevention controls, the extension of the PFMEA with newly identified failure modes, and the identification of observability gaps.

Validation on the Paderborn bearing benchmark demonstrates perfect cluster-to-hypothesis matching across four failure modes, with one ghost cluster and one failure mode correctly identified.
The laser welding case study confirms applicability under real manufacturing conditions, where two of three failure families are recovered with good accuracy.
The partial misclassifications of $f_\gamma$ highlight that alignment correctness is bounded by the completeness of the PFMEA and the separability of failure clusters in feature space.

Future work should address robustness under geometric cluster overlap, sensitivity to incomplete PFMEA records, and quantitative evaluation of alignment correctness across a broader range of manufacturing domains.

\bibliography{references}

\end{document}